\documentclass[conference]{IEEEtran}
\IEEEoverridecommandlockouts
\usepackage{cite}
\usepackage{amsmath,amssymb,amsfonts}
\usepackage{algorithmic}
\usepackage{graphicx}
\usepackage{textcomp}
\usepackage{xcolor}
\usepackage{booktabs}
\usepackage{multirow}
\usepackage{placeins}
\usepackage{balance}
\def\BibTeX{{\rm B\kern-.05em{\sc i\kern-.025em b}\kern-.08em
    T\kern-.1667em\lower.7ex\hbox{E}\kern-.125emX}}
\begin{document}

\title{DAGC: Efficient Decision-Aware Graph Condensation via Target-Masked Prototype Generation}

\author{
\IEEEauthorblockN{Junjie Li}
\IEEEauthorblockA{
\textit{School of Computer Science}\\
\textit{Sichuan Normal University}\\
Chengdu 610101, China\\
twavesand@gmail.com
}
}
\maketitle

\begin{abstract}
Graph condensation aims to generate a compact synthetic graph from a large-scale original graph, thereby reducing the computational and storage costs of training graph neural networks. Existing efficient graph condensation methods typically compress graph information by aligning the class-wise feature distributions of the original and synthetic graphs. However, under high compression ratios, preserving only the overall class distributions may be insufficient to retain the fine-grained discriminative information required for node classification. In particular, nodes belonging to the same class may exhibit different confusion tendencies toward distinct non-target classes, yet such intra-class discriminative differences have not been sufficiently considered by existing methods. To address this issue, we propose DAGC, a decision-aware and lightweight graph condensation framework. DAGC leverages classification decision information to construct a non-target class bias distribution that characterizes the discriminative differences among same-class nodes with respect to different competing classes. This distribution is combined with node semantic representations to guide intra-class prototype partitioning, after which synthetic nodes are generated through aggregation in the propagated feature space. DAGC requires neither repeated matching of training gradients or parameter trajectories nor iterative optimization of complex synthetic graph structures, enabling graph condensation with low computational and memory overhead. In this way, DAGC preserves fine-grained intra-class discriminative information while maintaining the ability to represent the original class distributions. Experiments on five node-classification benchmarks demonstrate competitive performance under the evaluated condensation ratios.
\end{abstract}


\section{Introduction}

\begin{figure*}[!t]
    \centering
    \includegraphics[width=\textwidth,trim=34bp 44bp 32bp 24bp,clip]{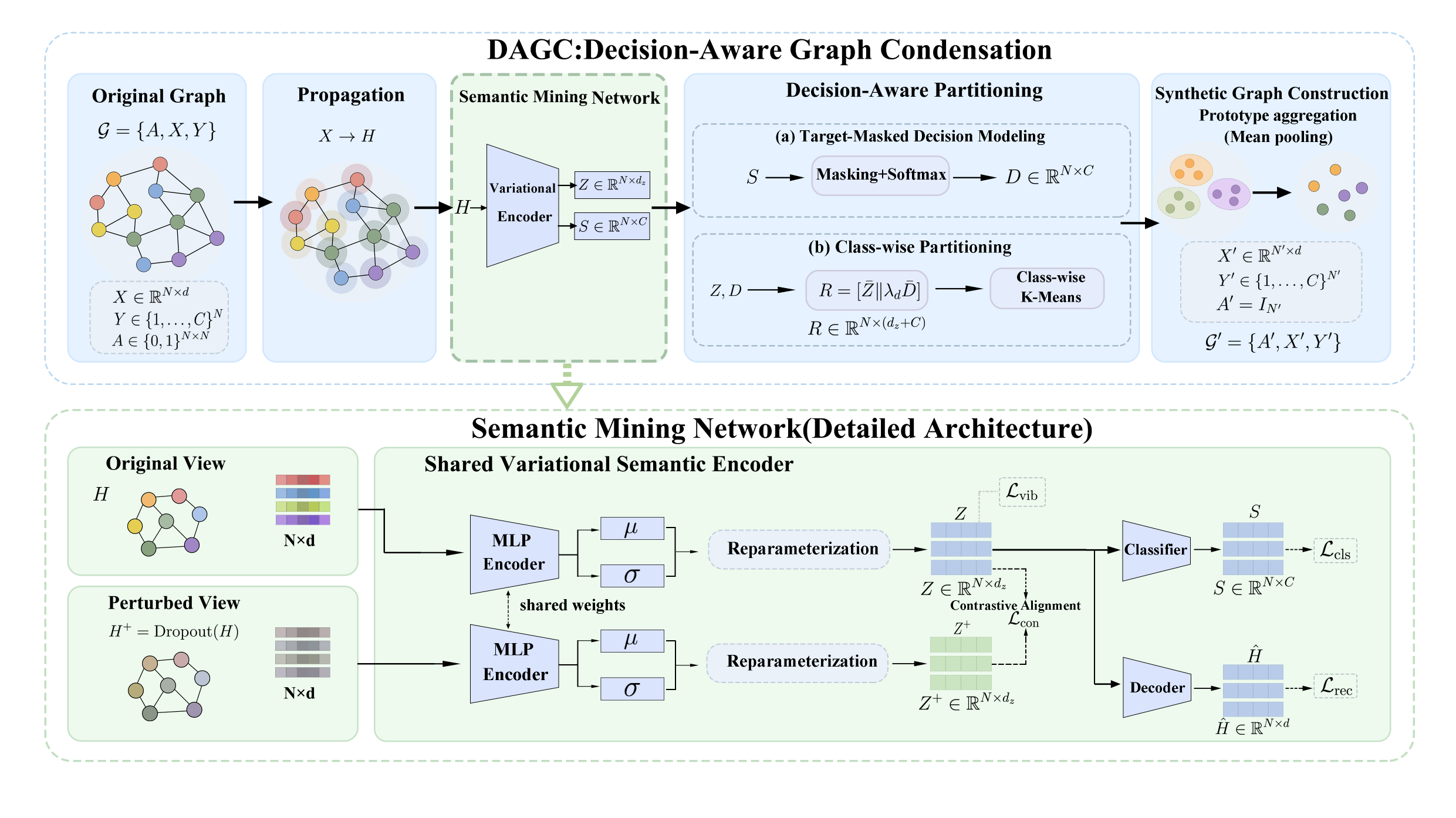}
    \caption{Overview of DAGC. Propagated features are encoded into semantic and target-masked decision representations, which guide class-wise prototype partitioning and aggregation.}
    \label{fig:framework}
\end{figure*}

Graph Neural Networks (GNNs) have become a fundamental paradigm for modeling graph-structured data. Through iterative message passing, GNNs jointly exploit node attributes and graph topology, achieving strong performance on downstream tasks such as node classification, link prediction, and graph classification~\cite{gao2025graph,kipf2016semi}. Beyond these conventional tasks, graph-based learning has been investigated in biomedical association prediction~\cite{L01,L47} and cloud service quality estimation~\cite{L02,L03}. Network-based representations have also been explored for temporal data analysis, including time series forecasting, carbon price prediction, and construction cost index estimation~\cite{M02,M03,M04}. Related representation learning techniques have further been investigated in temporal sensing networks and recommendation systems~\cite{L04,L06}.

With the increasing scale and complexity of real-world relational data, learning informative representations from large-scale networks has become an important research problem. Representative studies have investigated the modeling of dynamically weighted directed networks and high-dimensional undirected networks through structured latent representations~\cite{L07,L10,L11}. Nevertheless, real-world graph datasets, including social networks and citation graphs, continue to grow rapidly, resulting in substantial computational and memory overhead when GNNs are trained on full graphs.

Graph condensation (GC) has emerged as an effective approach to alleviating these scalability bottlenecks~\cite{gao2025graph,sun2024gc,gong2026gc4nc}. It synthesizes a compact surrogate graph from a large original graph while preserving essential information for training downstream GNNs. Among the downstream tasks studied in graph condensation, node classification has received extensive attention~\cite{gong2026gc4nc}. A central challenge is therefore to preserve class-discriminative information during condensation.

Among existing graph condensation approaches, distribution matching aligns feature distributions in a shared representation space~\cite{zhang2025data,xiao2024simple,Zhao_2023_WACV,zhao2023improved}, providing an efficient alternative to gradient and trajectory matching. However, existing distribution-matching methods primarily focus on class-wise feature distribution consistency and rarely model the fine-grained relationships between intra-class nodes and different non-target classes. Such relationships contain useful discriminative information because they indicate which competing classes each node is more likely to be confused with. Even when nodes from the same class have similar feature representations, they may exhibit different confusion tendencies toward distinct competing classes. Merging these heterogeneous nodes into a single synthetic prototype may preserve the overall class distribution while discarding fine-grained information required to distinguish adjacent classes. This problem becomes more severe under high-compression settings, where each synthetic node must represent many original nodes with diverse confusion patterns.

This observation motivates the following research question: given a limited budget of synthetic nodes, how can representative prototypes be constructed to preserve both the global class distribution and the intra-class discriminative diversity toward different competing classes? Addressing this question involves three challenges. First, overemphasizing cross-class confusion signals may bias synthetic prototypes toward local decision boundaries, whereas partitioning nodes solely according to feature similarity may merge nodes with distinct confusion directions and consequently weaken discriminative information. Second, non-target class biases are often weakly expressed in standard classification outputs because conventional training encourages predictions to concentrate on the ground-truth class, suppressing the relative differences among non-target classes. Third, the resulting method should retain the lightweight computational advantage of distribution-matching frameworks.

To address these challenges, we propose Decision-Aware Graph Condensation (DAGC), a lightweight prototype generation framework for graph condensation. We first learn compact semantic representations to support intra-class prototype partitioning. We then construct target-masked distributions by masking the ground-truth logit and renormalizing the predictions over the remaining competing classes. These distributions characterize each node's relative confusion tendency toward different non-target classes. Finally, we jointly leverage semantic representations and target-masked distributions to divide intra-class nodes into multiple prototype groups and generate synthetic nodes in the propagated feature space. The overall framework is illustrated in Fig.~\ref{fig:framework}.

Our main contributions are summarized as follows:
\begin{itemize}
    \setlength{\itemsep}{0pt}
    \setlength{\parskip}{0pt}
    \setlength{\parsep}{0pt}
    \item We identify an important factor in graph condensation under high-compression settings: preserving intra-class discriminative diversity toward different non-target classes can provide useful information for learning fine-grained classification boundaries.
    \item We develop a lightweight decision-aware graph condensation framework that balances class-distribution preservation, discriminative-information retention, and computational efficiency.
    \item We conduct experiments on five standard graph benchmarks and observe competitive node-classification performance under the evaluated condensation ratios.
\end{itemize}

\section{Related Work}

\subsection{Graph Representation Learning}

The effectiveness of graph learning largely depends on the ability to capture informative structural relationships and feature interactions. To enhance the expressive capability of graph representations, existing studies have extended conventional graph convolution through tensor-based operations and high-order transformations~\cite{L16,L17}, while modularized and dual-stream architectures have provided alternative mechanisms for organizing graph information~\cite{L52,L76}. Structural information has also been integrated into latent factor analysis and pooling operations to facilitate the representation of high-dimensional and incomplete data~\cite{L18,L19}.

A particularly important aspect of graph representation learning is the aggregation of contextual information. Personalized propagation, adaptive neighborhood modeling, and node collaboration have been investigated to exploit different types of structural dependencies~\cite{L44,L45,L46}. In addition to structural modeling, auxiliary learning objectives have been introduced to support node classification under limited supervision~\cite{L20}.

The scope of relational representation learning has further expanded from static structures to dynamic and incomplete observations. Dynamic graph mixing and attention-based visibility graph modeling provide different approaches to capturing temporal dependencies~\cite{L12,M01}, while filtering-based latent factor analysis and prediction-sampling mechanisms have been investigated to represent temporally evolving and sparse data~\cite{L30,L31}. Network representation has also been studied under federated and privacy-constrained settings~\cite{L09}.

These studies primarily address how informative representations can be extracted from complex data. Graph condensation introduces a further challenge: how to preserve such information when the number of training nodes is substantially reduced.

\subsection{Graph Condensation and Data-Efficient Learning}

Learning with limited computational and data resources is a fundamental problem in machine learning. Rather than relying solely on increasing model capacity or data availability, existing research has explored different mechanisms for improving resource utilization. At the model level, low-rank tensor decomposition and knowledge distillation have been investigated to reduce parameter redundancy and transfer learned knowledge~\cite{L13,L14}, while contrastive distillation provides another mechanism for representation-oriented knowledge transfer~\cite{L15}.

Reducing redundant information at the feature level constitutes another direction of research. Online feature selection methods based on latent factor analysis, decision-theoretic mechanisms, and fuzzy learning have been developed to identify informative features from streaming data~\cite{L32,L33,L34}. In scenarios where supervision is limited, semi-supervised learning and active learning provide alternative mechanisms for exploiting available data~\cite{L35,H01}. Related challenges concerning data availability have also been investigated in prediction tasks involving sparse observations~\cite{H04}.

Unlike these approaches, graph condensation directly addresses the size of the training graph by constructing a compact synthetic dataset that preserves the information required for downstream learning~\cite{gao2025graph,sun2024gc,gong2026gc4nc}.

Existing graph condensation methods have explored different mechanisms for preserving task-relevant information. Gradient- and trajectory-matching methods construct synthetic data by aligning training gradients or model optimization trajectories. Early dataset condensation and distillation studies explored gradient and trajectory matching~\cite{zhao2021dataset,Cazenavette_2022_CVPR}, and related graph condensation methods further developed these objectives for graph-structured data~\cite{jin2021graph,10.1145/3534678.3539429,zheng2023structure,zhang2024navigating}. However, repeatedly simulating the model optimization process can introduce substantial computational overhead. Distribution matching provides an efficient alternative by aligning class-level feature distributions between the original and condensed graphs in a shared representation space~\cite{zhang2025data,xiao2024simple,Zhao_2023_WACV,zhao2023improved}. Related studies have further explored efficient graph condensation through kernel regression, information bottlenecks, eigenbasis matching, and precomputed features~\cite{10.1145/3589334.3645694,DBLP:conf/www/FangLSGZWW024,DBLP:conf/icml/LiuBS24,pmlr-v267-li25aa}.

Despite these advances, reducing condensation costs while preserving fine-grained discriminative information remains an important challenge. In particular, preserving the overall class distributions may not be sufficient to characterize the diversity of decision relationships among nodes belonging to the same class.

\subsection{Computationally Efficient Learning}

Computational efficiency plays a critical role in learning from large-scale and high-dimensional data. In addition to reducing model complexity and training data size, substantial research has focused on improving the efficiency of the underlying learning and optimization procedures.

One important direction concerns accelerated numerical optimization. Momentum-based learning strategies have been investigated in latent factor analysis to facilitate efficient representation learning~\cite{L54,L55,L70}. More advanced acceleration mechanisms, including generalized Nesterov acceleration and second-order optimization, have also been investigated for high-dimensional matrix and tensor representations~\cite{L61,L62,L63}. For constrained learning problems, alternating-direction optimization provides a different approach to organizing the optimization process~\cite{L53,L56,L68,L69}.

Computational scalability has also been addressed through more efficient utilization of computing resources. Parallel and distributed optimization strategies have been investigated in large-scale latent factor learning~\cite{L05,L27}, and parallel optimization algorithms for incomplete matrix factorization have been systematically reviewed~\cite{L57}. Further developments incorporate adaptive and asynchronous gradient updates~\cite{L59,L67}. Randomized learning mechanisms and extended stochastic gradient algorithms provide additional alternatives for processing high-dimensional and sparse data~\cite{L58,L60}.

Another direction focuses on the adaptability of optimization procedures. Control-inspired learning strategies have incorporated proportional, integral, and derivative mechanisms into parameter updates~\cite{L64,L65,L66}. Related acceleration and optimization techniques have also been explored for dynamic network representation, where temporal variations introduce additional modeling requirements~\cite{L08,L71,L72}.

Beyond numerical optimization, neural architecture design provides another avenue for addressing computational requirements in application-specific tasks. Examples include attention-based radar activity recognition and spiking neural network-based position regression~\cite{H02,H03}.

Although these research directions address computational challenges through different mechanisms, most focus on the design of learning algorithms, optimization procedures, or model architectures. Graph condensation provides a complementary data-centric approach by reducing the amount of data involved in downstream training.

\subsection{Compact Representation and Prototype Learning}

Reducing data redundancy while preserving informative characteristics is a central problem in representation learning. Latent representation methods address this problem by mapping high-dimensional observations into structured representation spaces. Neural factorization and autoencoding architectures have been investigated to capture complex latent relationships in high-dimensional data~\cite{L21,L48,L73,L74}. Alternative representation mechanisms, including hash-based learning, multilayered factorization, and nonnegative latent factor models, provide different ways of characterizing underlying data structures~\cite{L22,L23,L24}.

The usefulness of latent representations depends not only on their compactness but also on the quality of the information they preserve. Adaptive divergence measures and diversified regularization mechanisms have been investigated to regulate latent representation learning~\cite{L25,L26,L28}. Robust factorization and autoencoding methods have further addressed the influence of noisy, incomplete, and corrupted observations~\cite{L29,L42,L43}.

However, complex data may contain heterogeneous information that cannot be adequately characterized by a single representation or similarity measure. Multi-space and multi-metric learning frameworks have explored complementary representation mechanisms and learning objectives~\cite{L49,L50,L51}. These studies illustrate different ways of incorporating complementary information into representation learning.

Beyond individual data representations, identifying representative groups is also important for discovering underlying data structures. Attributed graph clustering and community search methods have investigated the joint utilization of structural and attribute information~\cite{L36,L37,L38}. Matrix factorization-based community detection methods provide another approach to identifying latent structural patterns~\cite{L39,L40,L41}. The integration of latent factor learning with feature-weighted fuzzy clustering has also been explored to identify meaningful groups from incomplete data~\cite{L75}.

While conventional representation learning and clustering primarily focus on feature reconstruction, structural modeling, or group discovery, prototype construction for graph condensation requires the resulting representations to retain information relevant to downstream classification. In particular, nodes belonging to the same class may exhibit similar semantic characteristics but different relationships with competing classes.

Motivated by this observation, DAGC jointly exploits compact semantic representations and target-masked decision information to guide class-conditional prototype partitioning. This design aims to preserve both semantic coherence and fine-grained intra-class discriminative diversity within a limited synthetic-node budget.

\section{Methodology}

\subsection{Problem Formulation and Framework Overview}

Let the original labeled graph be $\mathcal G=(\mathcal V,\mathcal E,\mathbf X,\mathbf Y)$ and the condensed graph be $\mathcal G'=(\mathcal V',\mathcal E',\mathbf X',\mathbf Y')$, where $N'=|\mathcal V'|\ll |\mathcal V|=N$. A class-wise synthetic-node budget $N'_c$ is determined
proportionally to the number of training nodes in each
class, with at least one synthetic node allocated to
each class.

DAGC treats condensation as class-conditional prototype construction. A useful prototype should summarize nodes that are semantically coherent and exhibit similar non-target decision tendencies. The framework contains three stages. First, lightweight propagation is applied to preprocess node features. Second, an auxiliary semantic model produces compact representations and target-masked decision information. Third, the two signals guide class-wise partitioning, after which propagated features are aggregated to construct synthetic nodes.

The representation used for partitioning is separated from the representation used for synthesis. The partitioning space is task-aware and emphasizes semantic and decision similarity, whereas the synthesis space uses the propagated features. This separation guides prototype discovery while preventing the final synthetic features from being directly identical to the auxiliary latent representations.

\subsection{Propagation-Aware Context Construction}

Raw node attributes do not explicitly contain the local context exploited by message-passing models. Nodes with similar features may reside in different neighborhoods and thus exhibit different semantics. Therefore, constructing prototypes solely from raw features may omit information introduced by graph propagation.

DAGC performs lightweight propagation on the original graph. Starting from $\mathbf H^{(0)}=\mathbf X$, the propagated representation is updated by
\begin{equation}
\mathbf H^{(l)}=(1-\alpha)\widehat{\mathbf A}\mathbf H^{(l-1)}+\alpha\mathbf X.
\label{eq:propagation}
\end{equation}
After $L$ steps, $\mathbf H=\mathbf H^{(L)}$ is used as the context-enhanced representation. The restart term preserves node-specific evidence, while neighborhood aggregation strengthens locally consistent patterns, following the general principle of personalized propagation~\cite{gasteiger2018predict}.

The propagated features then serve two roles: they provide contextualized inputs to the semantic encoder and form the space in which the final synthetic features are constructed.

\subsection{Compact Semantic Representation Learning}

Propagation-enhanced features may still contain noise and information unnecessary for prototype discovery. DAGC therefore uses a lightweight variational semantic encoder to obtain a compact partitioning representation. For node $i$, the encoder defines the latent posterior
\begin{equation}
q_{\phi}(\mathbf z_i\mid\mathbf h_i)
=\mathcal N\!\left(\boldsymbol\mu_i,\operatorname{diag}(\boldsymbol\sigma_i^2)\right).
\label{eq:posterior}
\end{equation}
During training, a latent sample is obtained through
\begin{equation}
\mathbf z_i=\boldsymbol\mu_i+\boldsymbol\sigma_i\odot\boldsymbol\epsilon_i.
\label{eq:reparameterization}
\end{equation}
Here, $\boldsymbol\epsilon_i$ is sampled from a standard Gaussian distribution. During condensation, the posterior mean is used to obtain deterministic node representations, avoiding unnecessary variation in prototype assignments. A linear classifier maps $\mathbf z_i$ to class logits $\mathbf s_i$.

The semantic model is trained with classification, variational, contrastive, and reconstruction objectives:
\begin{equation}
\mathcal L_{\mathrm{sem}}
=\lambda_{\mathrm{cls}}\mathcal L_{\mathrm{cls}}
+\lambda_{\mathrm{vib}}\mathcal L_{\mathrm{vib}}
+\lambda_{\mathrm{con}}\mathcal L_{\mathrm{con}}
+\lambda_{\mathrm{rec}}\mathcal L_{\mathrm{rec}}.
\label{eq:semantic_objective}
\end{equation}
For the $N_{\mathrm{tr}}$ training nodes and $C$ classes, the classification term is
\begin{equation}
\mathcal L_{\mathrm{cls}}
=-\frac{1}{N_{\mathrm{tr}}}
\sum_{i=1}^{N_{\mathrm{tr}}}
\log\frac{\exp(s_{i,y_i})}
{\sum_{k=1}^{C}\exp(s_{ik})}.
\label{eq:classification_loss}
\end{equation}
It organizes the latent space according to the supervised task. The variational term regularizes the posterior toward a standard Gaussian distribution:
\begin{equation}
\mathcal L_{\mathrm{vib}}
=\frac{1}{2N_{\mathrm{tr}}}
\sum_{i=1}^{N_{\mathrm{tr}}}\sum_{r=1}^{d_z}
\left(\mu_{ir}^{2}+\sigma_{ir}^{2}
-\log\sigma_{ir}^{2}-1\right).
\label{eq:vib_loss}
\end{equation}
For contrastive regularization, a dropout-perturbed feature view is re-encoded as $\mathbf z_i^{+}$. Let $\bar{\mathbf z}_i$ and $\bar{\mathbf z}_i^{+}$ be the $\ell_2$-normalized representations and $a_{ij}=\bar{\mathbf z}_i^{\top}\bar{\mathbf z}_j^{+}/\tau_{\mathrm c}$. We define
\begin{equation}
\mathcal L_{\mathrm{con}}
=\frac{1}{B}\sum_{i=1}^{B}\!\left[-\alpha_{\mathrm c}a_{ii}
+\beta_{\mathrm c}\log\!\sum_{j\ne i}\exp(a_{ij})\right].
\label{eq:contrastive_loss}
\end{equation}
Here, $B$ is the mini-batch size; the positive pair is aligned by the first term and excluded from the negative aggregation in the second term~\cite{hassani2020contrastive}. Let $g_{\psi}$ denote the decoder and $d_h$ the propagated feature dimension. The reconstruction term is
\begin{equation}
\mathcal L_{\mathrm{rec}}
=\frac{1}{N_{\mathrm{tr}}d_h}
\sum_{i=1}^{N_{\mathrm{tr}}}
\left\lVert g_{\psi}(\mathbf z_i)-\mathbf h_i\right\rVert_2^2.
\label{eq:reconstruction_loss}
\end{equation}
It prevents the compact representation from discarding excessive propagated context. Together, the four terms preserve task discrimination, regularize the latent space, improve perturbation consistency, and limit information loss.

Semantic similarity describes what a node represents, but it does not fully describe how the node is positioned relative to other classes. Same-class nodes can have similar semantic content while approaching different competitors. DAGC therefore complements the latent representation with a decision-oriented description.

\subsection{Target-Masked Decision Modeling}

Once a classifier becomes confident, its output is usually dominated by the ground-truth class. This is appropriate for prediction but less useful for analyzing intra-class differences because the dominant target response can hide the relative ordering of the remaining classes. DAGC masks the target component and renormalizes the non-target logits as
\begin{equation}
d_{ik}=
\begin{cases}
0, & k=y_i,\\[2pt]
\dfrac{\exp(s_{ik}/\tau_{\mathrm d})}
{\sum_{j\ne y_i}\exp(s_{ij}/\tau_{\mathrm d})}, & k\ne y_i.
\end{cases}
\label{eq:masked_distribution}
\end{equation}
The resulting vector $\mathbf d_i$ is not a soft label and does not replace the original supervision. It acts as a relational descriptor that records the relative preference of node $i$ among non-target alternatives, while $\tau_{\mathrm d}$ controls its smoothness.

Prior knowledge-distillation research has shown that relative responses among non-target classes can provide useful discriminative information for knowledge transfer~\cite{DBLP:conf/cvpr/ZhaoCSQL22}. Inspired by this observation, DAGC uses differences in non-target responses as a complementary signal for describing intra-class decision diversity rather than treating them as a conclusion already established for graph condensation. Two nodes may share the same label and similar target confidence while preferring different competing classes; the target-masked representation exposes this distinction.

Decision information is used together with semantic information rather than by itself. A decision-only representation may overemphasize uncertain boundary examples, whereas a semantic-only representation may overlook class-relative differences. Their combination maintains content coherence while preserving diversity relevant to neighboring classes.

\subsection{Decision-Aware Class-Wise Partitioning}

The semantic representation and target-masked distribution are independently normalized and combined as
\begin{equation}
\mathbf r_i=
\left[
\frac{\mathbf z_i}{\lVert\mathbf z_i\rVert_2}
\,\Big\Vert\,
\lambda_{\mathrm d}\frac{\mathbf d_i}{\lVert\mathbf d_i\rVert_2}
\right].
\label{eq:joint_representation}
\end{equation}
The coefficient $\lambda_{\mathrm d}$ controls the contribution of the decision signal. Independent normalization prevents either component from dominating merely because of its numerical scale.

Partitioning is performed independently within each class, guaranteeing label purity and changing the clustering task from discovering classes to describing the internal organization of each known class. For class $c$, let $K_c=\min(N'_c,N_c)$. The class-wise groups are obtained by minimizing
\begin{equation}
\min_{\{\mathcal C_{c,j}\}}
\sum_{j=1}^{K_c}\sum_{i\in\mathcal C_{c,j}}
\left\lVert\mathbf r_i-\mathbf m_{c,j}\right\rVert_2^2.
\label{eq:classwise_partition}
\end{equation}
Here, $\mathbf m_{c,j}$ denotes the center of the $j$-th group. A coherent group contains nodes with related semantic content and compatible non-target tendencies, making it more suitable for aggregation than a collection defined only by label membership.

The synthetic budget determines how many local representatives can be retained. The joint space allocates this limited capacity to distinctions that are likely to matter for classification. This is most important under high compression, where a poor grouping can eliminate an entire local mode after aggregation. DAGC therefore prioritizes differences that change semantic identity or competing-class relationships while allowing smaller within-mode variations to be summarized together.

\subsection{Synthetic Prototype Construction and Overall Workflow}

After the class-wise groups are determined, each synthetic feature is constructed by averaging the propagated features in the corresponding group:
\begin{equation}
\mathbf x'_{c,j}
=\frac{1}{|\mathcal C_{c,j}|}
\sum_{i\in\mathcal C_{c,j}}\mathbf h_i.
\label{eq:prototype_feature}
\end{equation}
The synthetic label is assigned as $y'_{c,j}=c$, and the synthetic adjacency matrix is set to the identity.

The order of partitioning and aggregation is central. DAGC first determines which nodes can reasonably be summarized together and only then constructs the representative feature. The final features are created in the propagated space rather than the auxiliary latent space: the latent representation is specialized for organizing nodes, whereas the propagated features retain graph feature information.

\section{Experiments}

\subsection{Experimental Setup}

We evaluate DAGC on five widely used node-classification datasets: CiteSeer, Cora, ogbn-arxiv, Reddit, and Flickr. Their basic statistics and official data splits are summarized in Table~\ref{tab:dataset_stats}. Following GCond~\cite{jin2021graph}, the condensation ratio is defined as $r=N'/N$, where $N'$ denotes the number of synthetic nodes. In the transductive setting, $N$ represents the total number of nodes in the original graph, whereas in the inductive setting, it represents the number of training nodes. Three condensation ratios are considered for each dataset. Specifically, the ratios are 0.36\%, 0.90\%, and 1.80\% for CiteSeer; 0.78\%, 1.30\%, and 2.60\% for Cora; 0.05\%, 0.25\%, and 0.50\% for ogbn-arxiv; 0.05\%, 0.10\%, and 0.20\% for Reddit; and 0.10\%, 0.50\%, and 1.00\% for Flickr.

During condensation, the complete original graph and training labels are used for transductive datasets, while only the training-induced subgraph and corresponding labels are used for inductive datasets. For downstream evaluation, we employ a two-layer GCN with 256 hidden units, trained on the condensed graph and evaluated on the test nodes of the original graph. We report the mean node-classification accuracy and standard deviation over five evaluation runs.

We compare DAGC with six representative graph-condensation methods: GCond~\cite{jin2021graph}, GCSR~\cite{liu2024graph}, SFGC~\cite{zheng2023structure}, SGDD~\cite{yang2023does}, SimGC~\cite{xiao2024simple}, and CGC-x~\cite{gao2025rethinking}. These baselines cover gradient matching, trajectory matching, structure preservation and reconstruction, representation alignment, and training-free class-wise prototype generation.For baseline comparisons, we adopt previously reported results when available.

\begin{table*}[t]
\centering
\caption{Statistics of the five datasets.}
\label{tab:dataset_stats}
\footnotesize
\setlength{\tabcolsep}{4pt}
\renewcommand{\arraystretch}{1.1}
\begin{tabular*}{\textwidth}{@{\extracolsep{\fill}}llrrrrc@{}}
\toprule
Dataset & Task Type & \#Nodes & \#Edges & \#Classes & \#Features & Training/Validation/Test \\
\midrule
CiteSeer & Transductive & 3,327 & 4,732 & 6 & 3,703 & 120/500/1,000 \\
Cora & Transductive & 2,708 & 5,429 & 7 & 1,433 & 140/500/1,000 \\
ogbn-arxiv & Transductive & 169,343 & 1,166,243 & 40 & 128 & 90,941/29,799/48,603 \\
Flickr & Inductive & 89,250 & 899,756 & 7 & 500 & 44,625/22,312/22,313 \\
Reddit & Inductive & 232,965 & 23,213,838 & 41 & 602 & 153,932/23,699/55,334 \\
\bottomrule
\end{tabular*}
\end{table*}

\subsection{Node Classification Performance}

Table~\ref{tab:main_results} reports the node-classification performance under fifteen dataset-ratio settings. DAGC achieves the best or tied-best result in nine settings, demonstrating strong overall competitiveness under the evaluated dataset-ratio settings.

DAGC reaches $73.7\%$ on CiteSeer at $0.36\%$ and $83.1\%$ on Cora at $0.78\%$, outperforming the strongest completed baselines by 2.3 and 0.9 percentage points, respectively. On Reddit, DAGC improves from $90.6\%$ to $92.4\%$ as the condensation ratio increases and attains the best or tied-best result at all three ratios. It also remains stable on Flickr, where the accuracy varies only from $47.1\%$ to $47.2\%$.On ogbn-arxiv, DAGC underperforms at the lowest condensation ratio, possibly because the limited class-wise prototype budget cannot adequately capture intra-class diversity, while the gap narrows to 0.5 percentage points at a 0.50\% ratio.

\begin{table*}[t]
\centering
\caption{Node classification accuracy (\%) under different condensation ratios. Bold and underlined values denote the best and second-best completed results, respectively. Whole denotes training on the original graph.}
\label{tab:main_results}
\footnotesize
\setlength{\tabcolsep}{3pt}
\renewcommand{\arraystretch}{1.1}
\begin{tabular*}{\textwidth}{@{\extracolsep{\fill}}llcccccccc@{}}
\toprule
Dataset & Ratio & GCond & GCSR & SFGC & SGDD & SimGC & CGC-x & DAGC & Whole \\
\midrule
\multirow{3}{*}{CiteSeer}
& 0.36\% & 70.6$\pm$0.9 & 68.1$\pm$1.1 & 70.7$\pm$1.2 & 70.5$\pm$0.5 & 66.7$\pm$1.7 & \underline{71.4$\pm$0.7} & \textbf{73.7$\pm$0.2} & \multirow{3}{*}{71.7$\pm$0.1} \\
& 0.90\% & 70.5$\pm$1.2 & 70.2$\pm$1.1 & 71.4$\pm$0.5 & 69.5$\pm$0.4 & \textbf{73.8$\pm$2.5} & 72.1$\pm$0.2 & \underline{73.5$\pm$0.0} & \\
& 1.80\% & 70.6$\pm$0.9 & 71.7$\pm$0.9 & 72.4$\pm$0.4 & 70.2$\pm$0.8 & 72.2$\pm$0.5 & \underline{72.6$\pm$0.2} & \textbf{73.5$\pm$0.4} & \\
\midrule
\multirow{3}{*}{Cora}
& 0.78\% & 80.2$\pm$0.3 & 81.0$\pm$0.3 & 80.7$\pm$0.3 & 80.3$\pm$0.8 & 80.3$\pm$0.2 & \underline{82.2$\pm$0.6} & \textbf{83.1$\pm$0.3} & \multirow{3}{*}{81.2$\pm$0.2} \\
& 1.30\% & 79.8$\pm$1.3 & 79.9$\pm$0.7 & 80.1$\pm$0.4 & 80.1$\pm$0.7 & 80.8$\pm$2.3 & \textbf{83.4$\pm$0.3} & \underline{82.7$\pm$0.2} & \\
& 2.60\% & 80.1$\pm$0.6 & 80.6$\pm$0.8 & 81.7$\pm$0.5 & 80.6$\pm$0.8 & 80.9$\pm$2.6 & \textbf{83.4$\pm$0.4} & \underline{82.4$\pm$0.2} & \\
\midrule
\multirow{3}{*}{ogbn-arxiv}
& 0.05\% & 59.2$\pm$1.1 & 60.6$\pm$1.1 & \textbf{65.5$\pm$0.7} & 60.8$\pm$1.3 & 63.6$\pm$0.8 & \underline{64.0$\pm$0.1} & 60.2$\pm$0.5 & \multirow{3}{*}{71.4$\pm$0.1} \\
& 0.25\% & 63.2$\pm$0.3 & 65.4$\pm$0.8 & 66.1$\pm$0.4 & 65.8$\pm$1.2 & \textbf{66.4$\pm$0.3} & \underline{66.3$\pm$0.3} & 64.5$\pm$0.1 & \\
& 0.50\% & 64.0$\pm$0.4 & 65.9$\pm$0.6 & \underline{66.8$\pm$0.4} & 66.3$\pm$0.7 & \underline{66.8$\pm$0.4} & \textbf{67.0$\pm$0.1} & 66.5$\pm$0.1 & \\
\midrule
\multirow{3}{*}{Flickr}
& 0.10\% & 46.5$\pm$0.4 & 46.6$\pm$0.3 & 46.6$\pm$0.2 & \underline{46.9$\pm$0.1} & 45.3$\pm$0.7 & 46.7$\pm$0.2 & \textbf{47.1$\pm$0.1} & \multirow{3}{*}{46.8$\pm$0.2} \\
& 0.50\% & \textbf{47.1$\pm$0.1} & 46.6$\pm$0.2 & \underline{47.0$\pm$0.1} & \textbf{47.1$\pm$0.3} & 45.6$\pm$0.4 & \underline{47.0$\pm$0.1} & \textbf{47.1$\pm$0.1} & \\
& 1.00\% & \underline{47.1$\pm$0.1} & 46.8$\pm$0.2 & \underline{47.1$\pm$0.1} & \underline{47.1$\pm$0.1} & 43.8$\pm$1.5 & 47.0$\pm$0.1 & \textbf{47.2$\pm$0.1} & \\
\midrule
\multirow{3}{*}{Reddit}
& 0.05\% & 88.0$\pm$1.8 & \underline{90.5$\pm$0.2} & 89.7$\pm$0.2 & \underline{90.5$\pm$2.1} & 89.6$\pm$0.6 & 90.3$\pm$0.2 & \textbf{90.6$\pm$0.1} & \multirow{3}{*}{93.9$\pm$0.0} \\
& 0.10\% & 89.6$\pm$0.7 & \underline{91.2$\pm$0.2} & 90.0$\pm$0.3 & \textbf{91.8$\pm$1.9} & 90.6$\pm$0.3 & 90.8$\pm$0.0 & \textbf{91.8$\pm$0.1} & \\
& 0.20\% & 90.1$\pm$0.5 & \underline{92.2$\pm$0.1} & 89.9$\pm$0.4 & 91.6$\pm$1.8 & 91.4$\pm$0.2 & 91.4$\pm$0.1 & \textbf{92.4$\pm$0.0} & \\
\bottomrule
\end{tabular*}
\end{table*}

\begin{figure*}[!t]
\centering
\begin{minipage}[t]{0.48\textwidth}
\centering
\includegraphics[width=\linewidth]{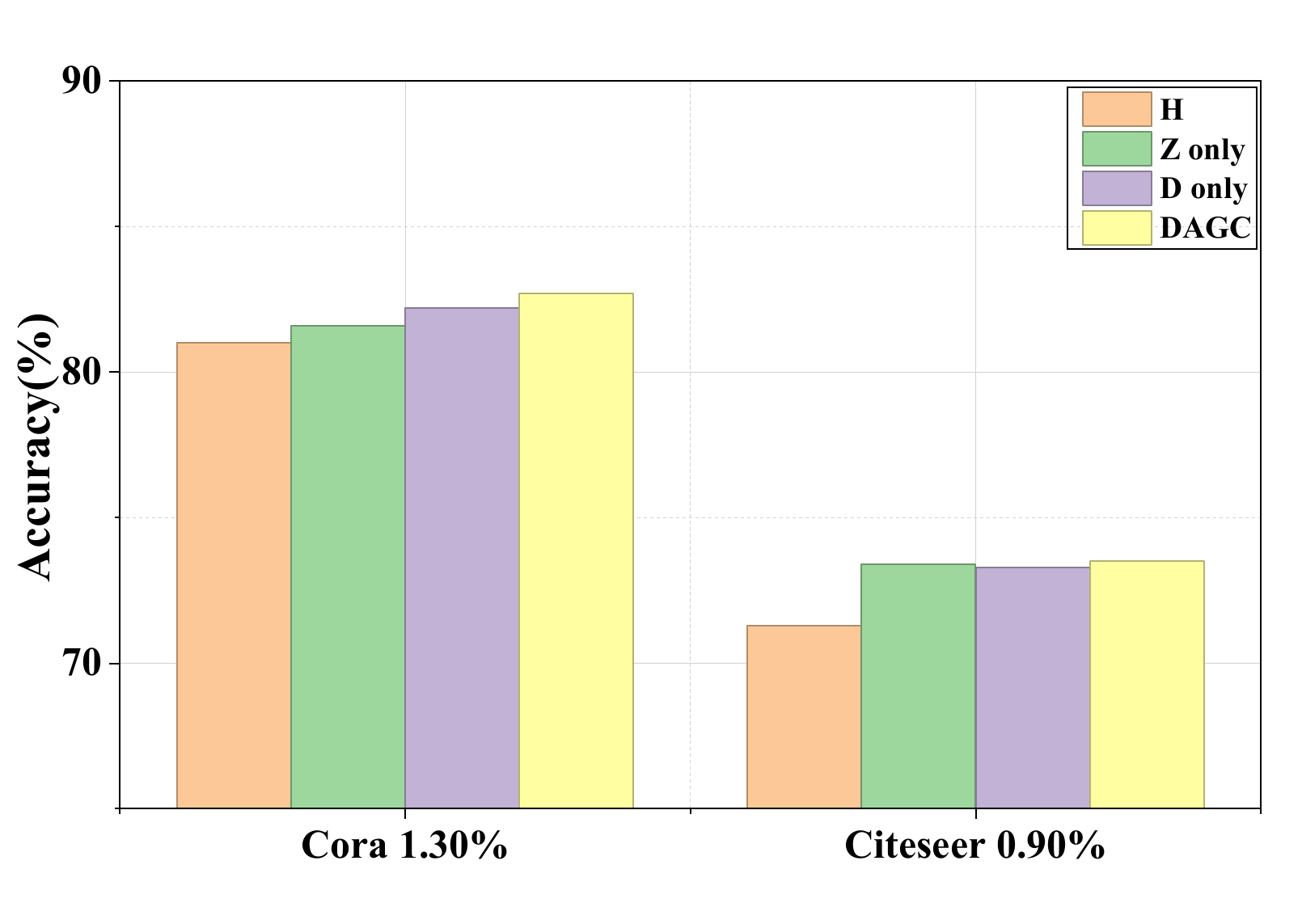}
\refstepcounter{figure}\label{fig:ablation_partition}
{\footnotesize Fig.~\thefigure. Ablation study on the representation used for class-wise prototype partitioning. Results are node classification accuracy (\%).\par}
\end{minipage}
\hfill
\begin{minipage}[t]{0.48\textwidth}
\centering
\includegraphics[width=\linewidth]{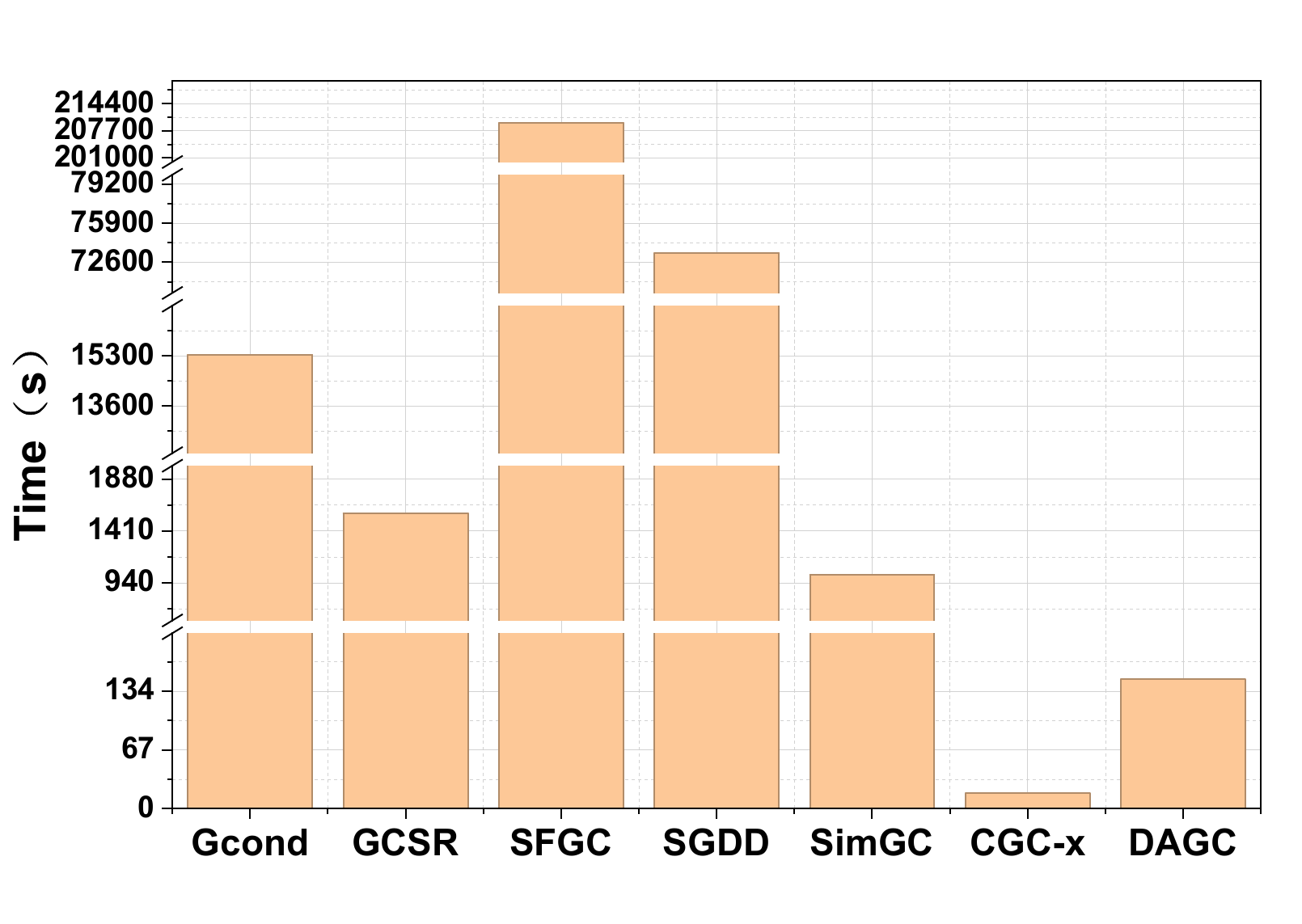}
\refstepcounter{figure}\label{fig:convergence}
{\footnotesize Fig.~\thefigure.Runtime comparison of DAGC and six representative graph condensation methods on Reddit \par}
\end{minipage}
\end{figure*}

\subsection{Ablation Study}
To investigate the effect of the representation space used for class-wise prototype partitioning, we compare four different partitioning strategies. The first directly performs class-wise clustering in the propagated feature space H . The second and third use the compact semantic representation Z (Z only) and the target-masked decision representation D (D only), respectively, for class-wise prototype partitioning. The fourth adopts the proposed semantic–decision representation by combining the compact semantic representation Z with the target-masked decision representation D to guide class-wise prototype partitioning. In all four settings, the class-wise synthetic-node budgets and the subsequent prototype construction procedure are kept unchanged. Therefore, this experiment mainly examines the effect of the partitioning representation space on the final condensation performance.

As shown in Fig. 2, on both Cora and CiteSeer, DAGC consistently performs better than directly clustering in the propagated feature space. Furthermore, both Z only and D only outperform H , while DAGC achieves the highest accuracy in both settings, indicating that semantic and decision information provide complementary benefits for prototype partitioning. This result indicates that relying only on propagated-feature similarity may be insufficient to determine which same-class nodes should be summarized by the same synthetic prototype. Propagated features mainly reflect feature-level similarity and do not explicitly describe the organization of same-class nodes in a task-related semantic space or their decision differences with respect to competing classes. In contrast, the proposed partitioning representation combines compact semantic information with target-masked decision information, allowing nodes with different semantic characteristics to be further distinguished before feature aggregation and thereby helping preserve more discriminative information during graph condensation.

\subsection{Efficiency Comparison}

We further evaluate the computational efficiency of DAGC on Reddit by comparing its runtime with six representative graph condensation methods on the same hardware platform. As shown in Fig. 3, DAGC exhibits a shorter runtime than GCond, GCSR, SFGC, SGDD, and SimGC, with only CGC-x achieving a lower runtime. These results indicate that DAGC maintains high computational efficiency while achieving competitive node classification performance.

\FloatBarrier
\section{Conclusion}

We presented DAGC, a lightweight decision-aware graph condensation framework that preserves fine-grained intra-class information without repeatedly matching gradients or parameter trajectories. DAGC propagates graph features, learns compact semantic representations, and constructs target-masked distributions that expose each node's relative preference for competing classes. The two signals jointly guide class-wise prototype partitioning, while the final synthetic features are generated by averaging propagated representations within each group.

Experiments on five benchmarks show that DAGC achieves the best or tied-best performance in nine of fifteen settings, with particularly strong results on CiteSeer, Cora, Reddit, and Flickr. These results support the central hypothesis that preserving non-target decision diversity can improve prototype quality under high compression. Overall, DAGC provides a simple and efficient approach for constructing compact graph training data while retaining useful semantic and discriminative information.

\FloatBarrier
\balance
\bibliographystyle{IEEEtran}
\bibliography{cite}

\end{document}